%% file: main.tex
\documentclass[11pt,letterpaper]{article}
\usepackage[margin=1in]{geometry}
\usepackage[T1]{fontenc}
\usepackage{lmodern,microtype}
\usepackage{amsmath,amssymb,graphicx,booktabs,multirow,xcolor,float,placeins,adjustbox}
\usepackage[numbers,sort&compress]{natbib}
\usepackage[colorlinks,allcolors=blue!50!black]{hyperref}
\usepackage[capitalize]{cleveref}
\usepackage{xspace}
\input{glyphtounicode}
\makeatletter
\DeclareRobustCommand\onedot{\futurelet\@let@token\@onedot}
\def\@onedot{\ifx\@let@token.\else.\null\fi\xspace}
\makeatother
\def\etal{\emph{et al}\onedot}
\def\eg{\emph{e.g}\onedot}

\input{macros}

\input{tables/colab_macros}
\newcommand{\papertitle}{A Sealed Benchmark for Forecasting Training-Recipe Gains at Small Scale}
\title{A Sealed Benchmark for Forecasting\\Training-Recipe Gains at Small Scale}
\author{\normalsize Shengwei Zhang\textsuperscript{1}\quad Shenkang Qian\textsuperscript{2}\quad Mo Shi\textsuperscript{2}\\[2pt]
        \normalsize Haoda Dai\textsuperscript{1}\quad Yuheng Song\textsuperscript{1}\quad Boming Zhang\textsuperscript{1}\\[4pt]
        \normalsize \textsuperscript{1}University of Pennsylvania\quad \textsuperscript{2}University College London}
\date{}
\hypersetup{pdftitle={\papertitle},pdfauthor={Shengwei Zhang, Shenkang Qian, Mo Shi, Haoda Dai, Yuheng Song, Boming Zhang}}
\begin{document}
\maketitle
\input{sec/0_abstract}
\input{sec/1_intro}
\input{sec/2_related}
\input{sec/3_problem}
\input{sec/4_method}
\input{sec/5_experiments}
\input{sec/6_discussion}
\input{sec/7_llm_statement}
\FloatBarrier
\bibliographystyle{plainnat}
\bibliography{references}

\clearpage
\section*{Supplementary Material}
\phantomsection
\addcontentsline{toc}{section}{Supplementary Material}
\setcounter{section}{0}
\setcounter{figure}{0}
\setcounter{table}{0}
\renewcommand{\thesection}{S\arabic{section}}
\renewcommand{\thefigure}{S\arabic{figure}}
\renewcommand{\thetable}{S\arabic{table}}
\renewcommand{\theHsection}{supplement.\arabic{section}}
\renewcommand{\theHfigure}{supplement.\arabic{figure}}
\renewcommand{\theHtable}{supplement.\arabic{table}}
\input{sec/S_supplement}
\end{document}

%% file: macros.tex
\newcommand{\npetstrain}{2950}
\newcommand{\npetssupport}{730}
\newcommand{\npetssealed}{3669}
\newcommand{\ncubtrain}{4820}
\newcommand{\ncubsupport}{1174}
\newcommand{\ncubsealed}{5794}
\newcommand{\npetsdup}{42}
\newcommand{\ncubdup}{10}
\newcommand{\nprobes}{16}
\newcommand{\ntargets}{11}
\newcommand{\ntasks}{196}
\newcommand{\nmethodtasks}{168}
\newcommand{\mpsthroughput}{444}
\newcommand{\totalgpuhours}{9.20}

%% file: tables/colab_macros.tex
\newcommand{\colabRepTasks}{14}
\newcommand{\colabRepLossDiff}{$-4.4\times10^{-5}$}
\newcommand{\colabRepAccDiff}{$-$.001}
\newcommand{\colabRepThroughput}{1.48}
\newcommand{\colabResCells}{324}

\newcommand{\colabResCorr}{.58}
\newcommand{\colabResRmseDiff}{.043}
\newcommand{\colabResRmsLocal}{.049}
\newcommand{\colabResWithin}{70}

\newcommand{\colabResBaseAccHi}{.875}
\newcommand{\colabResBaseAccLo}{.637}
\newcommand{\colabResDecidable}{115}
\newcommand{\colabResSignKept}{83}
\newcommand{\colabResStillDecidable}{61}
\newcommand{\colabResBgHi}{.028}
\newcommand{\colabResBgLo}{.079}
\newcommand{\colabResCorrFlat}{.77}
\newcommand{\colabResCorrNat}{.25}

\newcommand{\colabTotalHours}{1.84}

%% file: sec/0_abstract.tex
\begin{abstract}
Whether a training change that raises in-distribution (IID) accuracy keeps its gain under other backgrounds, textures, image quality or occlusion is usually settled by running every condition. We ask when the paired gain of a recipe over its matched baseline can instead be forecast from a few measured conditions, and test this with a sealed, costed protocol: strategies see a fixed number of cheap probe interventions, or real retrains at other training conditions, and are scored on interventions and training conditions their selectors never see, with all forecasts frozen before the unlock. On \ntasks{} models (\nmethodtasks{} recipe tasks and 28 ERM baselines) of two small ImageNet-pretrained CNN backbones trained at 112\,px for 10 epochs (20 for the long-schedule recipe) on Oxford-IIIT Pet and CUB-200-2011 (natural-trained ERM clean accuracy .45--.71; .17--.57 under correlated flat backgrounds), we compare 27 strategies. Our pre-registered candidate, paired transport, fails its rule on every split. Post hoc, model-free rules prove hard to beat: copying each target from its nearest probe in a semantic descriptor ties the best model when the recipe family is new to the bank (.029 vs .029 RMSE at four probes), and copying from all 15 probes (21\,s, 15\% of one retrain) is lower (.027) but not distinguishable from it once recipes are resampled; the bank of previously studied recipes helps only when it holds the query's family, which in this design also means a larger bank (72 vs 20 tasks). By post hoc rank statistics, a semantic Gaussian process is the best model-based forecaster on worst-split error at four probes, but its average lead over the runner-up is not distinguishable from zero. Across training conditions, a post hoc decomposition shows that retraining measures the gain, and that for new families, interpolating from retrained sibling conditions has lower error than bank ridge on the conditions not retrained at 400\,s (.023 vs .038; natural-trained queries, three probe-matched targets; recipe-level Holm $p{=}.20$). A post hoc 224\,px re-run of 14 tasks on another device and precision changes paired effects by as much as their size (correlation .58), so every conclusion is scoped to this small-scale regime.
\end{abstract}

%% file: sec/1_intro.tex
\section{Introduction}
\label{sec:intro}

A training change improves the in-distribution (IID) accuracy of an image classifier: a background-randomising augmentation, mixup, label smoothing, stronger weight decay, a longer schedule. Before adopting it, a practitioner wants to know whether the gain survives other backgrounds, textures, image quality and occlusion. Evaluation panels exist for this~\cite{xiao2021noise,moayeri2022comprehensive,hendrycks2019imagenetc,hendrycks2021manyfaces,wiles2022finegrained}, and the exhaustive answer is to evaluate the recipe and its baseline under every condition and, if the question concerns the recipe rather than one model, to retrain both under every alternative training condition. We ask when the conditions that were \emph{not} run can be forecast from those that were, and whether a model is needed to do so.

We study this as forecasting with sealed targets (\cref{sec:problem}). The quantity of interest is the \emph{paired} gain $\Delta(\tau,t)$ of a recipe over its matched baseline under an executable intervention $t$, measured on the same images with the same transformation seeds. A strategy sees a query recipe/baseline pair, a pool of probe interventions with measured costs and a bank of responses from previously studied recipes, and forecasts the gain on sealed interventions its selector never sees; it is scored by forecast error, interval coverage and the rate of wrong adoption decisions. At Level~A probes are cheap (the whole pool costs 20.7\,s, about 15\% of one retrain) and targets are as cheap as probes, so Level~A tests forecasting from a few probes, not cost-constrained design; at Level~B the items are retrains at other training conditions, about a hundred times the cost of a probe, and cost binds. Unlike effective robustness~\cite{taori2020measuring} and accuracy-on-the-line~\cite{miller2021accuracy}, which relate one model's shifted accuracy to its IID accuracy, and active model comparison~\cite{sawade2012active}, which samples test items to decide which of two models has lower risk, our items are interventions and retrains with measured costs, the unit is a recipe, and the targets are sealed.

\paragraph{Pre-registration.} Before any sealed outcome was read we fixed the strategies, splits, budgets and a primary contrast with a falsification rule, and froze every forecast with code hashes. The rule pitted \emph{paired transport}, a predictor we designed to exploit per-image paired responses, against a semantic Gaussian process (GP) at four probes. It is met on no split; we report this negative result, and label as post hoc every analysis added after the unlock, including the zero-model baselines.

\paragraph{Findings.} We trained \ntasks{} models (\nmethodtasks{} recipe tasks and 28 ERM baselines; six recipes, two backbones, four training conditions, two to three seeds) on Oxford-IIIT Pet and CUB-200-2011, evaluated \nprobes{} probes and \ntargets{} sealed targets, and scored 27 frozen strategies (\cref{sec:setup,sec:results}). All findings are scoped to training at 112\,px; a post hoc 224\,px re-run moves paired effects by as much as their size (\cref{sec:discussion}).

\emph{(1) Model-free copy rules are hard to beat (post hoc).} When the query's recipe family is absent from the bank, copying each target from its nearest revealed probe in a semantic descriptor ties the best model at four probes (.029 vs .029 RMSE) and copying from all 15 probes is lower on pooled RMSE (.027), a difference that is undecided once recipes are resampled; the bank adds value only when it holds the family, which here also means a 72- rather than 20-task bank (copy rules .026--.037 against .023--.024 for the best models there).

\emph{(2) The semantic GP is the most robust \emph{model-based} forecaster, narrowly (post hoc).} Among the 27 strategies it has the lowest worst-split RMSE and regret at four probes, but its lead in mean RMSE is $-.0009$ $[-.0022,+.0005]$, it ranks 13th of 27 on adoption error, and its error grows outside the probe pool's semantic hull: it forecasts new levels and nearby families of interventions, not new types in general.

\emph{(3) The pre-registered candidate does not win.} Paired transport loses to the GP on new families ($+.0063$; post hoc Holm $p<.001$), its held-out-backbone advantage ($-.0033$) is undecided once recipes and shared baselines are resampled, and its evidence-weighted mixture collapses onto bank ridge (both post hoc).

\emph{(4) Across training conditions, retraining measures (post hoc decomposition).} A retrained condition is known to within sampling error. For conditions not retrained, linear interpolation in training correlation from retrained sibling conditions has lower error than the bank models on new families (.023 vs .038 for bank ridge at 400\,s); bank ridge is better or tied only when the family is banked.

\paragraph{Contributions.} (i) A sealed, costed protocol and replay harness in which interventions, recipes and strategies can each be extended independently. (ii) A response bank of \nmethodtasks{} recipe tasks $\times$ \nprobes{}+\ntargets{} interventions with per-image paired outcomes and measured costs on two datasets with masks. (iii) Model-based and (post hoc) zero-model baselines on a shared footing, which show that copy and interpolation rules set the bar. (iv) A pre-registered negative result with its full ledger. All of this is demonstrated on one bank at small scale; replication at realistic scale and on a second bank is future work.

%% file: sec/2_related.tex
\section{Related work}
\label{sec:related}

\paragraph{Comparing learning algorithms through interventions.}
ModelDiff~\cite{shah2023modeldiff} compares two learning algorithms by finding distinguishing feature transformations with datamodels~\cite{ilyas2022datamodels}; GIFT~\cite{zablocki2026gift} turns counterfactual edits into global hypotheses verified by intervention. Both explain models after the fact and neither forecasts the paired gain on edits that were not run; we adapt both as baselines (a distinguishing-transformation selector and a hypothesis-posterior predictor).

\paragraph{Background, texture and corruption robustness.}
ImageNet-9~\cite{xiao2021noise} defines the background-swap probes we build on, in the spirit of Waterbirds~\cite{sagawa2020groupdro}; RIVAL10~\cite{moayeri2022comprehensive} and Salient ImageNet~\cite{singla2022salient} probe foreground/background and core/spurious regions with masks and region-wise noise; MetaShift~\cite{liang2022metashift} and NICO++~\cite{zhang2023nicopp} benchmark spurious context more broadly. Supervised background randomisation follows Xiao~\etal~\cite{xiao2021noise} and the background augmentations Ryali~\etal~\cite{ryali2021background} proposed for self-supervised learning. Our blur/JPEG/downscale family follows ImageNet-C~\cite{hendrycks2019imagenetc}. ImageNet CNNs are texture-biased~\cite{geirhos2019texture}; standard augmentation can increase reliance on texture and co-occurring objects~\cite{shah2023modeldiff}, whereas naturalistic colour, noise and blur augmentation reduces texture bias~\cite{hermann2020origins}. Mintun~\etal~\cite{mintun2021interaction} predict an augmentation's benefit on a corruption from augmentation--corruption similarity in a learned transform space and show that the benefit degrades significantly on perceptually dissimilar corruptions. Our semantic GP is a hand-designed, paired, cross-recipe version of that idea; what is new here is the paired recipe gain, a bank across recipes, measured costs and sealed evaluation, and our per-target breakdown reproduces their warning.

\paragraph{Predicting performance from cheap measurements.}
Accuracy-on-the-line~\cite{miller2021accuracy} and effective robustness~\cite{taori2020measuring} relate a model's shifted accuracy to the IID trend on a probit~\cite{miller2021accuracy} or logit~\cite{taori2020measuring} scale; Taori~\etal also find that robustness to synthetic shifts transfers poorly to natural ones. Agreement-on-the-line~\cite{baek2022agreement}, ATC~\cite{garg2022atc}, DOC~\cite{guillory2021doc}, ProjNorm~\cite{yu2022projnorm} and AutoEval~\cite{deng2021autoeval}, which regresses accuracy on a meta-set of transformed images, predict the accuracy of individual models. Efficient benchmarking~\cite{polo2024tinybenchmarks,vivek2024anchor,perlitz2024efficient} and active testing~\cite{kossen2021activetesting,kossen2022ase} estimate scores or rankings from item subsets, and active comparison~\cite{sawade2012active} samples test items to decide which of two models has lower risk under a labelling budget. We forecast a paired difference between two \emph{recipes}, and our items are costed interventions and retrains rather than test points. Our $\Delta$-on-the-line baseline regresses the target gain on the IID gain on the raw scale (the gain is a difference of accuracies); a probit-scaled variant is untested.

\paragraph{Experimental design and active experiment selection.}
Bayesian experimental design~\cite{rainforth2024bed,foster2021dad}, cost-aware multi-task variants~\cite{swersky2013mtbo} and BALD~\cite{houlsby2011bald} are mature; our selector, which minimises summed predictive variance over the targets, is transductive experimental design~\cite{yu2006transductive}. Anwar~\etal~\cite{anwar2025active} select robot-policy evaluations by information gain per cost with a dropout surrogate, evaluated by offline replay; related work selects training runs to fit scaling laws~\cite{scalinglaw2026active} or scores experiment specifications by information per cost~\cite{arxidin2026informative}, and research-agent systems and benchmarks automate or evaluate the loop around such choices~\cite{lu2024aiscientist,schmidgall2025agentlab,nathani2025mlgym,wen2026autosciencebench,agenticscientist2026}. None of them evaluates forecasts of a recipe's gain against sealed targets or against zero-model copy rules.

%% file: sec/3_problem.tex
\section{Budgeted forecasting of a paired gain}
\label{sec:problem}

\paragraph{Units.}
A \emph{root} $i$ is an image with a foreground/background trimap. An \emph{intervention} $t$ is an executable, seeded transformation $T_t$ of a root (background replacement, blur, JPEG, occlusion, \ldots; \cref{sec:setup}). A \emph{task} $\tau=(\mathcal{D},b,c,m,s)$ is a training recipe $m$ on dataset $\mathcal{D}$ with backbone $b$, training condition $c$ and seed $s$; its \emph{baseline} is the ERM task with the same $(\mathcal{D},b,c,s)$, trained on the same roots, in the same sample order, from the same initialisation. A recipe \emph{family} is the recipe $m$ alone, irrespective of dataset, backbone, condition and seed.

\paragraph{Paired response.}
For a task and an intervention we observe, on a set of roots $R$,
\begin{equation}
\begin{aligned}
z_i(\tau,t)&=\mathbb{1}[f_\tau(T_t x_i)=y_i]-\mathbb{1}[f_{\mathrm{base}(\tau)}(T_t x_i)=y_i],\\
\Delta(\tau,t)&=\tfrac{1}{|R|}\textstyle\sum_{i\in R} z_i(\tau,t),\qquad z_i\in\{-1,0,1\}.
\end{aligned}
\label{eq:delta}
\end{equation}
Because both arms see the same transformed image, the sampling variance of $\Delta$ is the paired one, $\widehat{\mathrm{Var}}(\Delta)=s^2_z/|R|$. Signed margin differences are recorded alongside and used as features.

\paragraph{Roles.}
Roots are split once and never change role: \emph{train} and \emph{support} roots come from the official training split (a salted hash sends one fifth to support), \emph{sealed} roots are the official test split. Interventions are split into a \emph{probe pool} $\mathcal{P}$ and a \emph{target set} $\mathcal{T}^\star$ that contains strength levels, texture families, quality levels and joint interventions absent from $\mathcal{P}$ (supplement, Table~S1). A \emph{calibration bank} $\mathcal{B}$ holds, for previously studied tasks, the responses to $\mathcal{P}\cup\mathcal{T}^\star$ on \emph{support} roots. For a new \emph{query} task only $\Delta(\tau,\mathrm{original})$ is free (it is the IID validation gain that motivated the study); every other probe $t\in\mathcal{P}$ must be paid for at its measured cost $\kappa_t$, and the target responses $\Delta(\tau,t^\star)$ on sealed roots are never visible to the selector.

\paragraph{Forecasting problem.}
A strategy consists of a predictor $g$ that maps revealed probe responses (per-image vectors, not only their means) and the bank to a mean and an interval for every $\Delta(\tau,t^\star)$, and a selector that chooses which probe to reveal next. Under a budget $B$ it is scored on sealed roots by
(i) RMSE and MAE of its forecasts,
(ii) 90\% interval coverage, and
(iii) the \emph{adoption error}, the fraction of decidable targets ($|\Delta|>2\,\mathrm{SE}$) on which the sign of the forecast disagrees with the sealed sign.
Level~A fixes a single query task and budgets probe evaluations; Level~B treats a recipe block (one recipe on one dataset, backbone and seed) across training conditions and budgets real retrains (\cref{sec:levelb}).

\paragraph{Costs.}
Probe evaluations cost 1.31--1.50 measured seconds each (both arms; read out post hoc) and the 15 costed probes 20.7\,s together, about 15\% of the median retrain of both arms (137\,s), so the Level~A budget is effectively a cardinality constraint; settings with expensive probes or non-executable shifts are not tested. Level~B items are retrains costing 127--336\,s, where the budget binds.

\paragraph{What this is not.}
A small forecast error does not identify a causal mechanism: a background intervention is a \emph{do}-operation on pixels, not on one semantic factor, so mechanism attribution is descriptive; every intervention is validated independently of any recipe (supplement, Sec.~S1).

%% file: sec/4_method.tex
\section{Strategies}
\label{sec:method}

All strategies receive the same inputs: the calibration bank, the semantic feature vector $\phi(t)$ of every intervention (background kind, class-correlation, blur, JPEG severity, downscale, occlusion fraction, foreground-removal flag, number of active components), the measured probe costs, and the per-image paired vectors $z_i$, $\Delta\mathrm{margin}_i$ of the probes revealed so far. None of them reads a sealed outcome.

\subsection{Predictors}
\label{sec:predictors}
\textbf{Bank mean} forecasts the bank average per target. \textbf{$\Delta$-on-the-line} regresses each target on the IID gain across bank tasks. \textbf{Bank ridge} regresses each target on the means of the revealed probes across bank tasks (penalty by leave-one-out; leave-one-task-out residuals give the interval); \textbf{bagged ridge} bootstraps bank tasks for an ensemble spread, standing in for the dropout surrogate of~\cite{anwar2025active}. \textbf{GP semantic} is a Gaussian process over interventions with an ARD kernel on $\phi(t)$, a bank-fitted mean function and a task offset, with hyper-parameters fitted once on bank residuals; it is the only predictor that can forecast an intervention type absent from the bank (regime R2). \textbf{Hypothesis posterior} (GIFT-style) keeps a posterior over one template per bank recipe family plus a ``none of the candidates'' hypothesis, updated with the revealed probe means.

\textbf{Paired transport (pre-registered candidate).} The predictors above use only probe \emph{means}. Paired transport also uses which images flip under a probe, how far their margins move, and image covariates. For a revealed probe set $S$ and target $t^\star$ it fits, on bank images,
\begin{equation}
z_i(t^\star)\approx w_0+\sum_{s\in S}\big[w_s\,z_i(s)+v_s\tanh(\tfrac12\Delta\mathrm{margin}_i(s))\big]+u^\top\mathrm{cov}_i ,
\label{eq:transport}
\end{equation}
by ridge regression and averages the fitted values over the query's support roots. Because the image level hurt on recipes that shift all margins at once during development, the deployed forecast mixes this component with bank ridge on the same probes, weighting each by a held-out predictive likelihood (leave-one-task-out on the bank times the likelihood of the query's own revealed probes). The interval, the six pre-registered ablations and the development record are in the supplement (Secs.~S3 and~S11).

\subsection{Selectors}
\label{sec:selectors}
\textbf{Fixed panel} reveals a pre-registered order that starts with background probes in the spirit of ImageNet-9 and Waterbirds (flat background $\rho{=}.1$, other-class real background, blur, JPEG, occlusion, \ldots). \textbf{Random} samples uniformly. \textbf{Greedy max-gain} reveals the probe with the largest forecast gain (the confirmation-seeking experimenter). \textbf{Uncertainty} reveals the probe whose own response is most uncertain. \textbf{Reference disagreement} scores a probe by the variance of the family templates' forecasts divided by noise times cost. \textbf{ModelDiff-adapted} reveals the probe whose per-image effect in the bank correlates best with the query's per-image margin difference on untouched images. \textbf{Transductive variance reduction (TVR)}, called EIG in the frozen identifiers, reveals the probe that maximises the expected reduction of predictive variance summed over the target set, per unit cost (cost-blind variants are also run); it is a cost-weighted greedy variant of transductive experimental design~\cite{yu2006transductive}, not a mutual-information criterion. For the GP, the reduction is closed form and, because the hyper-parameters are fixed by the bank and the surrogate is Gaussian, it does not depend on the revealed values: GP + TVR is a non-adaptive design that reveals one probe order per split for every query (supplement, Sec.~S10). For bank ridge, the ``expected variance after'' is the bank leave-one-out residual spread after adding the candidate, with the penalty re-chosen by the same leave-one-out; this is forward stepwise feature selection on the 20 (LOFO) or 72 (held-out) bank tasks, pooled over the four training conditions, and it too yields one order per split. Only the hypothesis posterior and paired transport adapt to the query. The pre-registered candidate strategy is TVR under paired transport.

\paragraph{Zero-model rules (post hoc).} Added after the unlock to calibrate the models, these use no bank and no fitted parameters. The \emph{nearest-probe copy} forecasts every target by the query's support-root gain on the available probe nearest in raw $\phi$ (ties averaged; mapping determined by $\phi$ alone, using no outcome, and listed in the supplement), with the probes revealed by GP + TVR, by the fixed panel, or with all 15 probes. The \emph{raw IID rule} forecasts every target by the free IID gain. At Level~B, \emph{sibling interpolation} forecasts a cell at a condition that was not retrained linearly in the training correlation $\rho_{\mathrm{train}}$ from the matched probe gains at the nearest available conditions below and above (natural counts as $\rho{=}0$), and copies the nearest one when the cell is not bracketed.

\subsection{Level B: budgeting retrains}
\label{sec:levelb}
At Level~B the unit is a recipe \emph{block}, a recipe on one (dataset, backbone, seed), across training conditions; each split has 12 blocks (six recipes $\times$ two seeds). Cells are (training condition, intervention) pairs; revealing a cell at the query's own condition costs its evaluation seconds, and the first cell at another condition additionally pays the measured training seconds of both arms. Targets are the sealed cells of three interventions (untouched images, real background $\rho{=}.5$, flat background $\rho{=}.3$) at the three other conditions: nine cells per block. The predictors apply to cells with $\phi$ extended by the training correlation. All probe cells together cost about 90\,s against 127--336\,s per retrain, and the replay spends until nothing is affordable, so a budget fixes how many conditions are retrained and a strategy only chooses the order of at most three retrains; settings with partial or cheaper retrains are untested.

%% file: sec/5_experiments.tex
\section{Experimental setup}
\label{sec:setup}

\paragraph{Data and roles.}
Oxford-IIIT Pet~\cite{parkhi2012pets} (37 classes, trimaps) and CUB-200-2011~\cite{wah2011cub} with the Farrell masks~\cite{farrell2022cubseg} (200 classes; soft masks thresholded into foreground/background/border). Images and masks are resized once to $112\times112$ and every intervention is generated on the fly from that copy. Roots: Pets \npetstrain{} train / \npetssupport{} support / \npetssealed{} sealed; CUB \ncubtrain{} / \ncubsupport{} / \ncubsealed{}; near-duplicates across the official split (\npetsdup{} and \ncubdup{} pairs) are kept, since both arms see the same roots.

\paragraph{Recipes and training.}
ResNet-18~\cite{he2016resnet} and MobileNetV3-small~\cite{howard2019mobilenetv3}, ImageNet-initialised~\cite{deng2009imagenet}. Training conditions: untouched images (\emph{natural}) and class-correlated flat backgrounds with $\rho_{\mathrm{train}}\in\{.95,.75,.50\}$. Recipes: ERM, background randomisation (half of the views receive a real background transplanted from an other-class training root~\cite{xiao2021noise,ryali2021background}), mixup~\cite{zhang2018mixup}, label smoothing~\cite{szegedy2016rethinking}, random erasing~\cite{zhong2020randomerasing}, $10\times$ weight decay and $2\times$ training length; SGD with momentum, cosine schedule~\cite{loshchilov2017sgdr}, 10 epochs (20 for the long recipe), batch 32, identical seeds, roots and sample order within a paired block. Seeds 29 and 43, plus seed 17 (development) for Pets/ResNet-18 only: \ntasks{} trained models, \nmethodtasks{} recipe tasks and 28 ERM baselines. These are small models: natural-trained ERM reaches a clean support-root accuracy of .71 (Pets, ResNet-18), .67 (Pets, MobileNetV3-small) and .45 (CUB, ResNet-18), and .53--.57, .39--.49 and .17--.23 under correlated flat backgrounds (descriptive).

\paragraph{Interventions.}
The supplement lists the \nprobes{} probes and \ntargets{} sealed targets (Table~S1) with validity checks (Sec.~S1). Background interventions change trimap-background pixels only, so a halo of original background survives in the unclassified border, weakening any reading of a background gain as background reliance. Of the 11 targets, four interpolate probe levels, two extrapolate them, two combine probe families, two use one new texture family (checker), and one is the untouched sealed image (\texttt{t\_original}, the free IID probe re-measured on sealed roots). The real-background probes and targets use the same transplant generator as the background-randomisation recipe, and random erasing mirrors the occlusion probes.

\paragraph{Splits and the bank-size confound.}
Leave-one-family-out (LOFO): Pets/ResNet-18 queries of one family (seeds 29, 43; 8 queries) with a bank of the other five families at seed 17 (20 tasks, 5 per condition); the six per-family splits are pooled into 48 queries. Held-out backbone (HB): MobileNetV3 queries with a 72-task ResNet-18 bank; held-out dataset (HD): CUB queries with a 72-task Pets bank (18 tasks per condition). The held-out banks contain the query's family, at the same seeds and conditions, and are larger: ``family new'' versus ``family banked'' is confounded with a 20- versus 72-task bank. Regime R1 banks contain target-type responses on support roots; R2 banks contain probe-type responses only. Level~A budgets: $k\in\{1,2,3,4,6,8\}$ probes beyond the free IID probe ($k{=}4$ costs about 5.3--5.6\,s).

\paragraph{Pre-registration and its outcome.}
Predictors and selectors were developed on the seed-17 Pets/ResNet-18 block using support roots only; the design document then fixed the splits, regimes, strategies, ablations, metrics and one primary contrast, paired transport + TVR against GP + TVR at $k{=}4$. Its rule rejects the hypothesis unless paired transport reduces RMSE relative to the \emph{better} of GP + TVR and GP + fixed panel by more than the width of the 90\% bootstrap interval on at least two of the three outer splits, and keeps that advantage when the baseline receives the same covariates. The rule did not fix how the six LOFO splits combine; we use the pooled view (added after the unlock); paired transport is worse than the better GP strategy on all six per-family splits. \emph{The rule is met on no split under its literal threshold}, and on one (HB, $-.0033$ against an interval width of .0041) under a weaker zero-exclusion reading; the hypothesis is rejected either way. Three pre-registered quantities are not reported: the cost to reach RMSE .02 (no strategy reaches it on the three main splits at any Level~A budget; the lowest RMSE is .021), the rank correlation of targets and the agreement of mechanism attribution with the design labels (\cref{sec:res-mech} gives a descriptive profile instead); $k{=}5,7$ were allowed but not run. Forecasts were frozen with code hashes and prediction-file hashes before sealed outputs became readable; the design document and scoring code were not hashed at freeze time, so the chain is self-attested, not a public registry. The full ledger, including one memory-bounding code change between replay and freeze, is in the supplement (Sec.~S9).

\paragraph{Statistics.}
The confirmatory family is the primary contrast (paired transport + TVR against GP + TVR) and the two comparisons its falsification rule names (against GP + fixed panel and the same-covariate, aggregate-only ablation) on the three splits, all fixed in the design document; grouping these 9 tests into one Holm family is post hoc, as is a second Holm family of 11 exploratory RMSE contrasts quoted in the abstract, findings and recommendations (supplement, Sec.~S10). Confirmatory $p$ come from one-sample $t$-tests on per-task RMSE differences, exploratory $p$ from two-sided bootstrap tests. Everything else is exploratory. Intervals are 90\% bootstrap intervals over query tasks; because each split has only 6 recipe and 8 shared-baseline clusters, we also report recipe-, baseline- and two-way-clustered intervals (supplement, Sec.~S10) and call a contrast \emph{undecided at the recipe level} when a clustered interval includes zero. ``Robust'' means lowest worst-split RMSE or lowest regret against the per-split best. Every number labelled post hoc was computed after the unlock from frozen forecasts and changes no forecast.

\paragraph{Compute.}
All training for the sealed study ran on an Apple M1 Pro GPU (fp32, \mpsthroughput{} images/s for ResNet-18; \totalgpuhours{} GPU-hours including failures and sealed evaluation, ledger in the supplement).

\section{Results}
\label{sec:results}
Each Level~A RMSE pools 528 forecasts (48 queries $\times$ 11 targets), of which 306--327 are decidable ($|\Delta|>2\,\mathrm{SE}$); the sealed-truth noise floor is .005--.008, and removing it changes the GP's RMSE by at most .001 (supplement, Sec.~S10). Level~B pools 108 cells (12 blocks $\times$ 9).

\begin{figure}[tbp]\centering
\includegraphics[width=\textwidth]{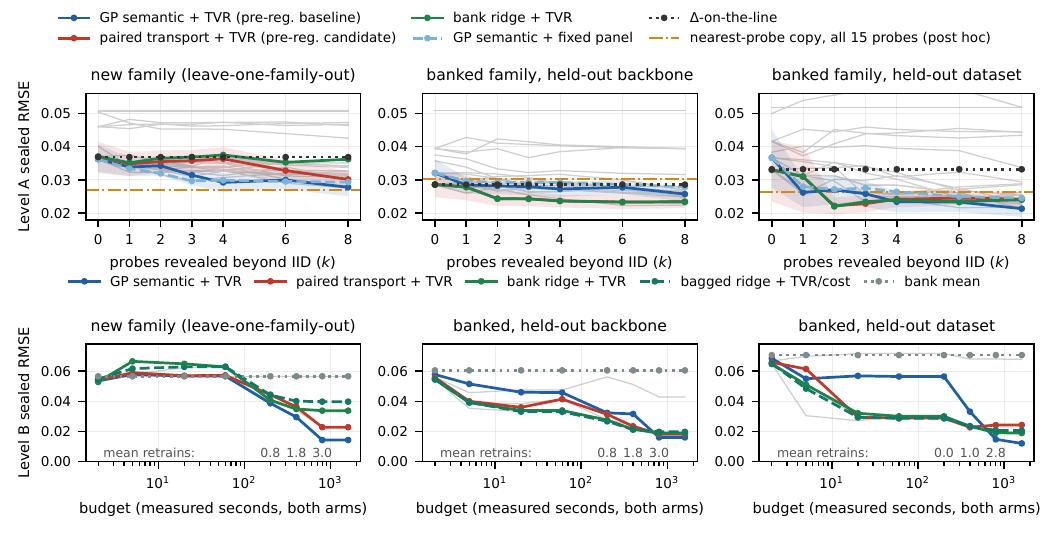}
\caption{Sealed RMSE of $\Delta$. Top: Level~A (R1) against probes revealed beyond the free IID probe; bands: 90\% task-bootstrap intervals of the two pre-registered strategies; dash-dotted: all-probe copy (post hoc). Bottom: Level~B (natural-trained queries) against budget in measured seconds (leftmost: zero), with the mean retrains chosen by GP + TVR. Grey: other strategies. Full plots in the supplement.}
\label{fig:main}
\end{figure}

\begin{table}[tbp]\centering\scriptsize
\caption{Level~A at $k{=}4$: sealed RMSE of $\Delta$ (pooled over the 528 forecasts of a split; in parentheses, post hoc, without the free target $t_{\mathrm{o}}{=}t_{\mathrm{original}}$), 90\% coverage and adoption error (share of decidable targets with a wrong forecast sign). Bold: lowest RMSE per split among the 27 frozen strategies at the displayed precision (ties bolded). Bottom: zero-model rules computed after the unlock (no interval); the all-probe copy costs 20.7\,s against about 5.3--5.6\,s for $k{=}4$. All strategies, budgets and per-family splits are in the supplement.}
\label{tab:main}
\adjustbox{max width=\linewidth}{\input{tables/main_k4_s4p}}
\end{table}

\subsection{Level A: model-free copy rules set the bar}
\label{sec:res-levela}
\paragraph{New family.}
When the query's recipe family is absent from the bank, every bank regression driven by TVR degrades, likely (untested) because stepwise LOO selection on a 20-task bank overfits (bank ridge .038, paired transport .036, bagged ridge .035 at $k{=}4$; .031--.033 with the fixed panel), and the semantic GP improves with budget to .029 (\cref{fig:main}, \cref{tab:main}). A copy rule does as well without any model (post hoc): copying each target from the nearest of the four fixed-panel probes scores .029 ($+.0003$ $[-.0027,+.0031]$ against the GP), from the GP's own four probes .030 ($+.0012$ $[.0000,+.0025]$), and from all 15 probes .027 ($-.0023$ $[-.0043,-.0001]$ over tasks, but post hoc $[-.0051,+.0005]$ over recipes and Holm $p{=}.44$), with the lowest LOFO adoption error in \cref{tab:main} (.14). The raw IID gain alone is worse (.045).

\paragraph{Banked family.}
When the bank holds the family, the bank regressions reach .024 at $k{=}4$ (bank ridge, bagged ridge and paired transport are within $4\times10^{-4}$ of one another) and the GP .023--.027, while the copy rules trail (.028--.037 at $k{=}4$; .030 and .026 from all probes). Bank ridge beats the GP on HB (post hoc; $.0033$ $[.0012,.0054]$ over tasks), but this is undecided under post hoc two-way clustering ($[-.0010,+.0075]$; Holm $p{=}.13$). The bank's value is thus shown for a family in a 72-task bank against one absent from a 20-task bank, not for family membership alone.

\paragraph{How robust is the GP (post hoc)?}
Averaged over the three splits the GP + TVR has the lowest RMSE at $k{=}4$ (.0266), but its lead over the runner-up (bagged ridge, cost-blind, .0275) is $-.0009$ $[-.0022,+.0005]$ and it ranks first in 83\% of bootstrap resamples; at $k{=}8$ it is not first (.0249 against .0246). It is most robust in the defined sense, with the lowest worst-split RMSE (.029) and regret (.0037) at $k{=}4$, but it ranks 13th of 27 on adoption error (.182 averaged over splits; best .150).

\paragraph{Probe-only banks and target novelty.}
With target-type responses removed from the bank (R2), the GP scores .028, .025 and .024 at $k{=}4$, within .003 of R1. A post hoc per-target breakdown qualifies what this shows: the GP's R1 error is .020--.021 on the five targets inside the convex hull of the probes in $\phi$ and .025--.035 on the six outside it, and .033--.036 on the two targets of the new checker family. Forecasting from a semantic description therefore works for new levels and nearby families of these synthetic interventions; natural or far-off shifts are untested. The free IID target is easy; \cref{tab:main} gives every RMSE without it.

\subsection{The pre-registered contrast is not supported}
\label{sec:res-prereg}
Paired transport + TVR minus GP + TVR at $k{=}4$ (mean per-task RMSE difference, pre-registered task-bootstrap interval) is $+.0063$ $[+.0042,+.0083]$ on LOFO, $-.0033$ $[-.0053,-.0012]$ on HB and $+.0015$ $[-.0002,+.0034]$ on HD. Post hoc, the Holm-adjusted $p$ are $<.001$, .054 and .30, and two-way clustered intervals are $[+.0028,+.0101]$ on LOFO and $[-.0075,+.0010]$ on HB (seed 29 alone $[-.0049,+.0014]$). The loss on new families holds under clustering and multiplicity; the HB advantage is undecided at the recipe level.

The mixture collapses onto bank ridge: post hoc, its median weight on the image-level component is below .001 at every $1\le k\le4$ on every split (supplement, Sec.~S11).

\subsection{Selectors, calibration and wrong adoptions}
\label{sec:res-select}
\paragraph{Selectors.}
Since GP + TVR and bank ridge + TVR reveal one learned order per split (post hoc extraction; supplement, Sec.~S10), the selector comparison is between a learned panel, a hand-designed panel and random order. In post hoc contrasts, the GP's learned panel beats random order on LOFO ($-.0041$ $[-.0056,-.0026]$) but not the fixed panel ($-.0013$ $[-.0028,+.0001]$), and beats the fixed panel on HB and HD ($-.0019$, $-.0026$) but not random order ($-.0004$, $-.0007$, both intervals include zero); the HB gain over the fixed panel is undecided under post hoc baseline clustering ($[-.0044,+.0005]$). For ridge, stepwise selection helps on the held-out splits and hurts on LOFO (\cref{tab:main}). Cost-aware and cost-blind TVR choose almost the same probes, as expected when costs differ by 14\%.

\paragraph{Calibration and adoption.}
In the rows of \cref{tab:main}, ridge-family intervals under-cover (.67--.80 at $k{=}4$), the hypothesis posterior over-covers (.93--.98) and the GP is closest to nominal (.85--.92). At $k{=}2$, bank ridge + TVR is wrong on 48/306 decidable HB gains against 73/306 for $\Delta$-on-the-line, an absolute cut of $.082$ $[.031,.139]$ (34\%; post hoc interval), but on HD the cut, 48/316 against 52/316 ($.013$ $[-.029,+.054]$), is indistinguishable from zero; on HD the bank regressions' RMSE also does not improve from two to four probes (.022 to .024). At $k{=}4$ no strategy is wrong on fewer than 10\% of decidable gains, and the two arms of the primary contrast are wrong on 11--24\% (supplement, Sec.~S10).

\subsection{Level B: what a retrain buys}
\label{sec:res-levelb}
Retrains cost 127--336\,s (median 137), so budgets of up to 60\,s buy probes only, and 200, 400 and 800\,s buy on average 0.8, 1.8 and 3 retrains (0, 1.0 and 2.8 on CUB; \cref{fig:main}). With probes only, no strategy improves on the bank mean for a new family (60\,s: .057--.063), while for a banked family bank ridge and bagged ridge halve it (.029--.034 against .061--.071) and the GP does not (.046--.057). A post hoc decomposition by whether a cell's condition was retrained (supplement, Sec.~S8) explains the rest. \emph{Retrained conditions are measured}: the GP scores .012--.019 on them, at the expected support-to-sealed sampling error (.014--.018), and a model-free copy of the neighbouring support-root cells scores .013--.017; adoption errors at 800\,s (.03--.12 for the GP) are therefore measurement, not forecasting.

\emph{Conditions not retrained} carry the forecasting content. For new families, linear interpolation in $\rho_{\mathrm{train}}$ from the retrained sibling conditions (post hoc) has lower error than the bank models on their own not-retrained cells: .023 against .038 for bank ridge at 400\,s ($-.0149$, $[-.0219,-.0057]$ over blocks, $[-.0218,-.0042]$ over recipes; recipe-level Holm $p{=}.20$) and .028 against .045 for the GP at 200\,s ($-.0168$ $[-.0257,-.0042]$ over blocks, $[-.0267,+.0022]$ over recipes); at 400\,s its lead over the GP (.033 against .044) is undecided. For banked families bank ridge is better than interpolation or tied (HB 200\,s: $+.0104$ $[+.0019,+.0191]$ in favour of ridge, $[-.0021,+.0218]$ over recipes; HD 400\,s: .025 against .030). Strategies retrain different conditions (post hoc count: GP and bank ridge retrain the same set in 0 of 12 blocks at 400\,s), so these comparisons are per strategy; on the cells that neither retrained the GP--ridge ordering is not stable (supplement, Sec.~S10). Sibling retrains do lower the error on a condition still not retrained when the family is new (bank ridge .057, .036, .030 after 0, 1, 2 retrains, $-.027$ $[-.034,-.019]$ over blocks, $[-.037,-.015]$ over recipes), but not when it is banked ($-.0015$ $[-.0090,+.0074]$ on HB; $[-.0112,+.0088]$ over recipes). All Level~B contrasts, their recipe-clustered intervals and Holm $p$ are post hoc (supplement, Sec.~S10).

\subsection{Mechanism profile (descriptive)}
\label{sec:res-mech}
Background randomisation is the only recipe with a large IID gain ($.162$ under class-correlated training, $.024$ under natural training); under natural training its sealed gain is concentrated on background ($+.120$) and joint background-plus-quality targets ($+.091$), absent on quality targets ($+.021$) and negative under heavy occlusion ($-.021$) (supplement, Sec.~S10). Reduced background reliance is the most consistent of the three candidate explanations with this profile, and the generic-regulariser and optimisation controls (label smoothing, longer training) move no target group by more than .025; operator familiarity is an alternative we did not separate, because the recipe trains on the same transplant generator as the real-background targets.

%% file: sec/6_discussion.tex
\section{Discussion}
\label{sec:discussion}

\paragraph{What the evidence supports.}
For ResNet-18 and MobileNetV3-small trained at 112\,px on these two datasets, three post hoc statements are supported, each scoped by its split. (i) \emph{Beat the copy rule first.} Probes are cheap enough to run them all (21\,s, 15\% of one retrain); copying each target from its nearest probe then forecasts a new family as well as any model (.027 against .029 for the GP), and trails bank ridge by .007 on the held-out backbone and by .002 (undecided) on the held-out dataset. (ii) \emph{A bank helps when it holds the family.} With the family present in a 72-task bank, bank regressions reach .022--.024 RMSE from two probes, and on the held-out backbone they cut wrong adoptions of $\Delta$-on-the-line from 24\% to 16\% of decidable gains; on the held-out dataset that cut is not distinguishable from zero. Without the family (and with a 20-task bank) the stepwise-selected bank regressions are worse than the copy rule, and the semantic GP is the only model that matches it. (iii) \emph{Retrain where you must know.} Retraining both arms at a condition measures the gain there to within sampling error; for a condition not retrained, interpolate from retrained siblings when the family is new, and use bank ridge only when it is banked.

\paragraph{Why paired transport did not deliver.}
Per-image flip and margin structure helps only on new families, where pure transport has a lower point RMSE than bank ridge (.033 against .038) but not the copy rule. The mixture weights each component by a product of per-task held-out likelihoods; with a product over 20--72 bank tasks the weights go to 0 or 1, the degeneracy of Bayesian model averaging. Stacking or pseudo-BMA weights~\cite{yao2018stacking} and ranking-based ensemble weights as in RGPE~\cite{feurer2018rgpe} are standard remedies that we did not test.

\paragraph{Limitations.}
\emph{Scale.} Models are small (natural-trained ERM clean accuracy .45--.71; .17--.57 under correlated flat backgrounds), most sealed gains lie within $\pm.03$, and one bank was built. A post hoc 224\,px re-run of 14 Pets tasks on another device (supplement, Sec.~S6) differs from the 112\,px effects by as much as the effects themselves (correlation \colabResCorr{}; \colabResCorrNat{} under natural training) while keeping the sign of \colabResSignKept\% of the decidable ones, and it confounds resolution with device and precision. Whether these statements hold at 224\,px, with larger backbones or on other datasets is untested; the 112\,px bank should not forecast gains at other resolutions. \emph{Targets.} Every target is an executable synthetic intervention, most inside or near the probes' semantic range; forecasting natural, off-hull or non-executable shifts, which is the case that motivates forecasting, is not tested, and a learned intervention distance~\cite{mintun2021interaction} is an untested alternative to $\phi$. \emph{Recipes.} The only large-effect recipe shares its generator with the real-background probes and targets; the bank contains no broad-augmentation (\eg AugMix~\cite{hendrycks2020augmix}) or spurious-correlation-mitigation recipe (\eg DFR~\cite{kirichenko2023dfr}); whether the ranking holds when effects are not generator-matched is untested. \emph{Design.} Family novelty is confounded with bank size; query tasks share ERM baselines and recipes, and several held-out contrasts are undecided under clustering; Level~B only orders at most three retrains. A defect made paired transport's lookahead reuse one target's mixture weight for all targets; a post hoc fixed replay moves the primary contrast at $k{=}4$ from $+.0063$ to $+.0046$ $[+.0025,+.0067]$ on LOFO and by under .0001 elsewhere; on LOFO it lowers paired transport's RMSE at $k\le4$ and raises it at $k{=}8$; no conclusion changes (Sec.~S10). \emph{Use.} A forecast with a small average error can still call the sign of an individual gain wrong (best strategy 10--16\%, primary-contrast arms 11--24\% of decidable gains here); such forecasts should inform which experiment to run, not replace the evaluation of a model before deployment.

%% file: sec/7_llm_statement.tex
\section*{LLM Usage Statement}
The authors report that they wrote the research code and the manuscript draft and performed the analyses used in this version. For these tasks, AI assistance was limited to running existing scripts. Codex (OpenAI) assisted with preprint formatting and editing this disclosure. The authors take responsibility for the final work.

%% file: sec/S_supplement.tex
\section{Intervention validity}
\label{sec:validity}
\begin{figure}[H]\centering
\includegraphics[width=\textwidth]{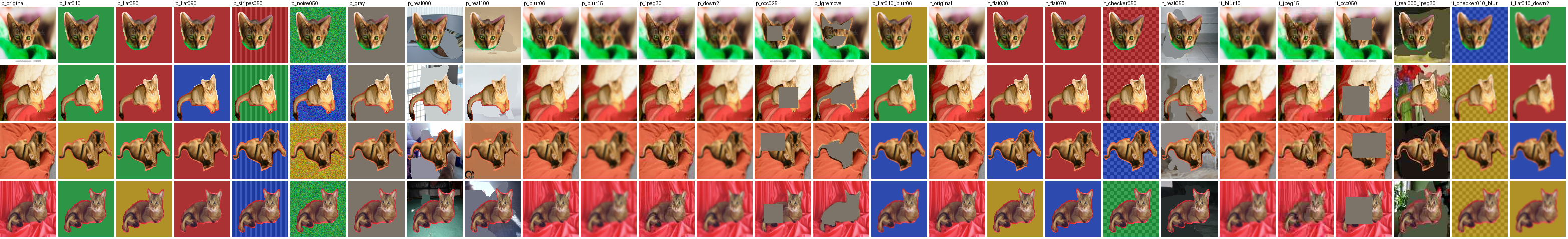}
\caption{Every probe (left block) and sealed target (right block) applied to four support roots of Oxford-IIIT Pet. Only trimap-background pixels change under background interventions; real backgrounds are transplanted from other-class training roots (their own foreground region is filled with that source's mean background colour); foreground interventions are explicit negative controls. Image source: Oxford-IIIT Pet~\cite{parkhi2012pets}. See the \href{https://www.robots.ox.ac.uk/~vgg/data/pets/}{dataset attribution and license terms}.}
\label{fig:grid}
\end{figure}
\begin{figure}[H]\centering
\includegraphics[width=\linewidth]{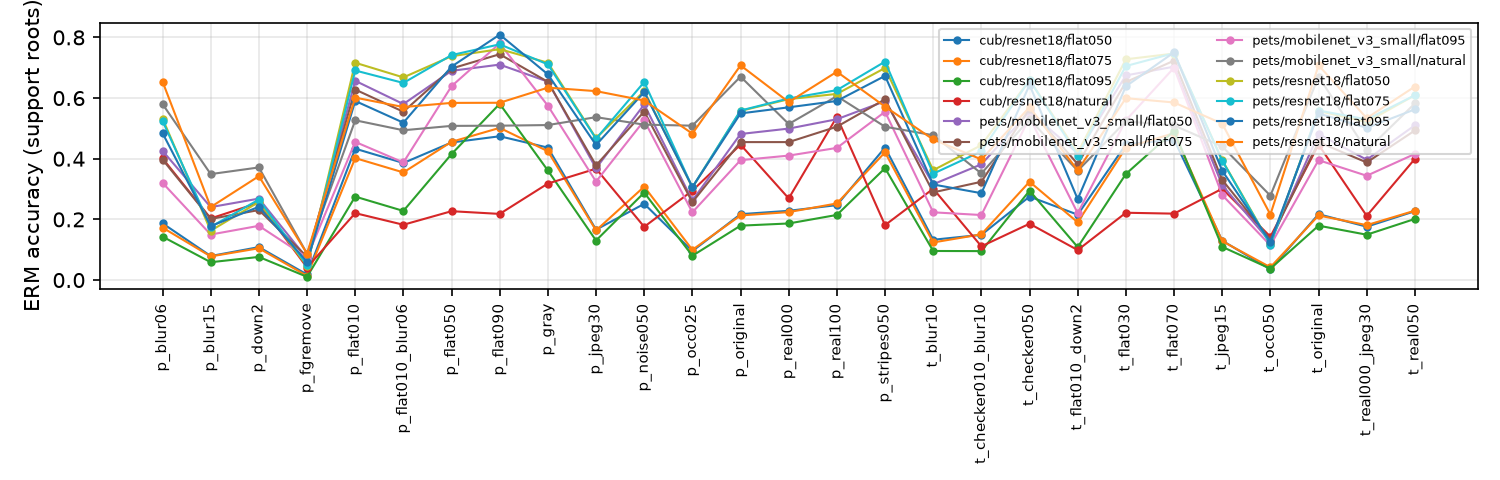}
\caption{Accuracy of the natural-condition ERM models on support roots under every condition: label preservation under background and mild quality interventions, collapse under foreground removal.}
\label{fig:validity}
\end{figure}
\begin{table}[H]\centering\caption{Probe interventions (pool $\mathcal{P}$) and sealed target interventions ($\mathcal{T}^\star$).}\label{tab:interventions}\adjustbox{max width=\linewidth}{\input{tables/interventions}}\end{table}

\section{Data audit}
\label{sec:audit}
Trimap codes are 1 (foreground), 2 (background) and 3 (unclassified border) in the Pets archive README; CUB soft masks are thresholded at $\ge.5$ (foreground) and $\le.05$ (background). Perceptual-hash (dHash, Hamming $\le4$) near-duplicate counts: Pets \npetsdup{} pairs across the official split, CUB \ncubdup{}. Roots never change role.

\section{Development-set record}
\label{sec:devrecord}
Predictors were developed on the seed-17 Pets/ResNet-18 block only (28 tasks), scored on target-type responses computed on \emph{support} roots; sealed files were unreadable (mode 000) throughout. \cref{tab:dev} reproduces the numbers that decided the final form of paired transport: leave-one-family-out over the six non-ERM families, $k{=}4$ probes revealed by TVR, RMSE of the forecast gain on the 11 targets. Pure image-level transport was best only on background randomisation, whose per-image responses are heterogeneous, and worse than the aggregate ridge on recipes that shift all margins (label smoothing). Within-task rank-normalised margins (RMSE .071 on background randomisation), one-hot flip indicators, and stacking weights fitted on the bank alone were tried and rejected on the same block. On the development block the adopted evidence-weighted mixture is tied with the strongest baselines (bagged ridge, GP semantic) at every budget and its interval coverage is no better than theirs; the paper's claims are scoped accordingly. No predictor was changed after the freeze.

\begin{table}[H]\centering\scriptsize\setlength{\tabcolsep}{3pt}
\caption{Development block (seed 17, support-root truth), RMSE at $k{=}4$ by held-out family. Not a result: recorded here because it fixed the method before the sealed unlock.}
\label{tab:dev}
\begin{tabular}{lccccccc}\toprule
predictor & bg\_rand & label\_sm & long & mixup & rand\_er & wd & mean\\\midrule
image-level transport only & .042 & .031 & .029 & .032 & .029 & .024 & .031\\
GP semantic & .043 & .022 & .020 & .032 & .025 & .026 & .028\\
bank ridge & .056 & .018 & .021 & .031 & .029 & .024 & .030\\
bagged ridge & .048 & .017 & .019 & .030 & .027 & .024 & .028\\
transport+aggregate, bank-only weights & .056 & .018 & .021 & .031 & .029 & .024 & .030\\
transport+aggregate, bank$\times$query evidence (final) & .051 & .018 & .020 & .031 & .029 & .022 & .029\\
\bottomrule\end{tabular}
\end{table}

\section{Full result tables}
\label{sec:fulltables}
Tables~\ref{tab:fulltables-first} onwards are generated from \texttt{results/scores.json} by \texttt{scripts/make\_result\_tables.py}; their rows were put in one fixed order and relabelled (\texttt{paper/tables/normalise\_tables.py}; numbers unchanged). ``TVR'' (transductive variance reduction) is the selector called \texttt{eig\_transductive} in the released identifiers, and ``PT ablation'' rows are the pre-registered ablations of paired transport. The pooled leave-one-family-out rows aggregate the six per-family splits (48 queries). Level~B tables follow in \cref{sec:levelbtables}.
\begin{table}[H]\centering\scriptsize\caption{Sealed RMSE of $\Delta$ vs.\ probes revealed ($k$): leave-one-family-out (pooled), regime R1.}\label{tab:fulltables-first}\input{tables/scores_lofo_pooled_R1}\end{table}
\begin{table}[H]\centering\scriptsize\caption{Sealed RMSE of $\Delta$ vs.\ probes revealed ($k$): held-out backbone, regime R1.}\input{tables/scores_heldout_backbone_R1}\end{table}
\begin{table}[H]\centering\scriptsize\caption{Sealed RMSE of $\Delta$ vs.\ probes revealed ($k$): held-out dataset, regime R1.}\input{tables/scores_heldout_dataset_R1}\end{table}
\begin{table}[H]\centering\scriptsize\caption{Sealed RMSE of $\Delta$ vs.\ probes revealed ($k$): leave-one-family-out (pooled), regime R2.}\input{tables/scores_lofo_pooled_R2}\end{table}
\begin{table}[H]\centering\scriptsize\caption{Sealed RMSE of $\Delta$ vs.\ probes revealed ($k$): held-out backbone, regime R2.}\input{tables/scores_heldout_backbone_R2}\end{table}
\begin{table}[H]\centering\scriptsize\caption{Sealed RMSE of $\Delta$ vs.\ probes revealed ($k$): held-out dataset, regime R2.}\input{tables/scores_heldout_dataset_R2}\end{table}
\begin{table}[H]\centering\scriptsize\caption{Sealed RMSE of $\Delta$ vs.\ probes revealed ($k$): leave-one-family-out: bg random, regime R1.}\input{tables/scores_lofo_bg_random_R1}\end{table}
\begin{table}[H]\centering\scriptsize\caption{Sealed RMSE of $\Delta$ vs.\ probes revealed ($k$): leave-one-family-out: label smoothing, regime R1.}\input{tables/scores_lofo_label_smoothing_R1}\end{table}
\begin{table}[H]\centering\scriptsize\caption{Sealed RMSE of $\Delta$ vs.\ probes revealed ($k$): leave-one-family-out: long train, regime R1.}\input{tables/scores_lofo_long_train_R1}\end{table}
\begin{table}[H]\centering\scriptsize\caption{Sealed RMSE of $\Delta$ vs.\ probes revealed ($k$): leave-one-family-out: mixup, regime R1.}\input{tables/scores_lofo_mixup_R1}\end{table}
\begin{table}[H]\centering\scriptsize\caption{Sealed RMSE of $\Delta$ vs.\ probes revealed ($k$): leave-one-family-out: random erasing, regime R1.}\input{tables/scores_lofo_random_erasing_R1}\end{table}
\begin{table}[H]\centering\scriptsize\caption{Sealed RMSE of $\Delta$ vs.\ probes revealed ($k$): leave-one-family-out: wd strong, regime R1.}\input{tables/scores_lofo_wd_strong_R1}\end{table}
\begin{table}[H]\centering\scriptsize\caption{$k{=}4$: RMSE, MAE, 90\% coverage, adoption error (decidable targets in parentheses): leave-one-family-out (pooled), regime R1.}\input{tables/k4_lofo_pooled_R1}\end{table}
\begin{table}[H]\centering\scriptsize\caption{$k{=}4$: RMSE, MAE, 90\% coverage, adoption error (decidable targets in parentheses): held-out backbone, regime R1.}\input{tables/k4_heldout_backbone_R1}\end{table}
\begin{table}[H]\centering\scriptsize\caption{$k{=}4$: RMSE, MAE, 90\% coverage, adoption error (decidable targets in parentheses): held-out dataset, regime R1.}\input{tables/k4_heldout_dataset_R1}\end{table}
\begin{table}[H]\centering\scriptsize\caption{$k{=}4$: RMSE, MAE, 90\% coverage, adoption error (decidable targets in parentheses): leave-one-family-out (pooled), regime R2.}\input{tables/k4_lofo_pooled_R2}\end{table}
\begin{table}[H]\centering\scriptsize\caption{$k{=}4$: RMSE, MAE, 90\% coverage, adoption error (decidable targets in parentheses): held-out backbone, regime R2.}\input{tables/k4_heldout_backbone_R2}\end{table}
\begin{table}[H]\centering\scriptsize\caption{$k{=}4$: RMSE, MAE, 90\% coverage, adoption error (decidable targets in parentheses): held-out dataset, regime R2.}\input{tables/k4_heldout_dataset_R2}\end{table}
\FloatBarrier
\section{Level B tables}
\label{sec:levelbtables}
\begin{figure}[p]\centering\includegraphics[width=\textwidth,height=.80\textheight,keepaspectratio]{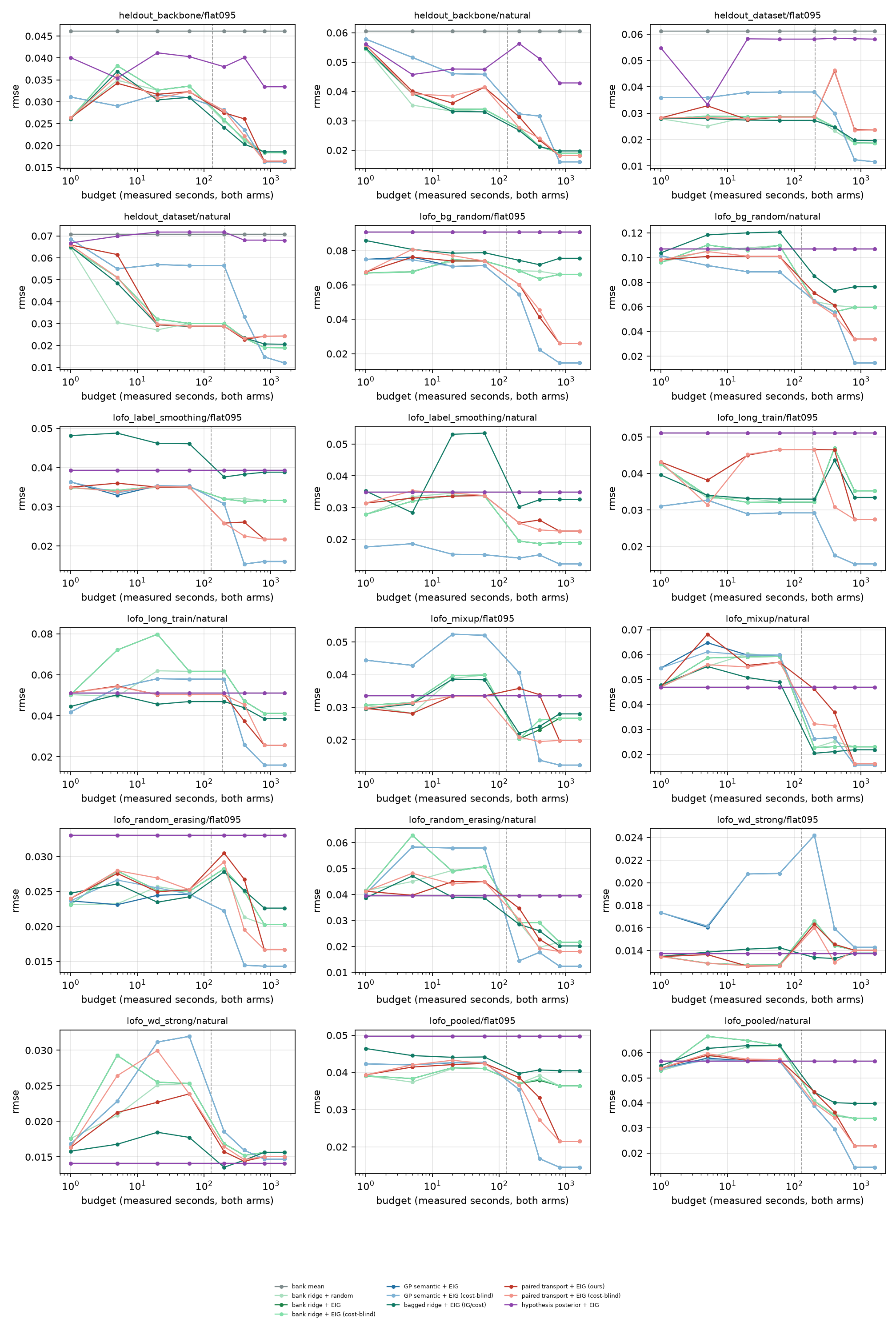}\caption{Level~B sealed RMSE vs.\ budget seconds, all splits and both query training conditions (strategy labels use the frozen identifiers: EIG = TVR; ``ours'' = paired transport, the pre-registered candidate).}\label{fig:levelbsupp}\end{figure}

In the Level~B tables a \emph{block} is a recipe on one dataset, backbone and seed (12 per split: six recipes $\times$ two seeds; the six per-family leave-one-family-out splits have two blocks each).
Budgets are measured seconds for both arms; the last row gives the mean number of retrains (other training conditions revealed) chosen by GP semantic + TVR at each budget. \cref{fig:levelbsupp} shows every split.
\begin{table}[H]\centering\scriptsize\caption{Level~B sealed RMSE vs.\ budget: leave-one-family-out (pooled, 12 blocks); query trained under natural.}\input{tables/levelb_lofo_pooled_natural}\end{table}
\begin{table}[H]\centering\scriptsize\caption{Level~B sealed RMSE vs.\ budget: leave-one-family-out (pooled, 12 blocks); query trained under flat095.}\input{tables/levelb_lofo_pooled_flat095}\end{table}
\begin{table}[H]\centering\scriptsize\caption{Level~B sealed RMSE vs.\ budget: held-out backbone (12 blocks); query trained under natural.}\input{tables/levelb_heldout_backbone_natural}\end{table}
\begin{table}[H]\centering\scriptsize\caption{Level~B sealed RMSE vs.\ budget: held-out backbone (12 blocks); query trained under flat095.}\input{tables/levelb_heldout_backbone_flat095}\end{table}
\begin{table}[H]\centering\scriptsize\caption{Level~B sealed RMSE vs.\ budget: held-out dataset (12 blocks); query trained under natural.}\input{tables/levelb_heldout_dataset_natural}\end{table}
\begin{table}[H]\centering\scriptsize\caption{Level~B sealed RMSE vs.\ budget: held-out dataset (12 blocks); query trained under flat095.}\input{tables/levelb_heldout_dataset_flat095}\end{table}
\begin{table}[H]\centering\scriptsize\caption{Level~B sealed RMSE vs.\ budget: leave-one-family-out: bg random (2 blocks); query trained under natural.}\input{tables/levelb_lofo_bg_random_natural}\end{table}
\begin{table}[H]\centering\scriptsize\caption{Level~B sealed RMSE vs.\ budget: leave-one-family-out: bg random (2 blocks); query trained under flat095.}\input{tables/levelb_lofo_bg_random_flat095}\end{table}
\begin{table}[H]\centering\scriptsize\caption{Level~B sealed RMSE vs.\ budget: leave-one-family-out: label smoothing (2 blocks); query trained under natural.}\input{tables/levelb_lofo_label_smoothing_natural}\end{table}
\begin{table}[H]\centering\scriptsize\caption{Level~B sealed RMSE vs.\ budget: leave-one-family-out: label smoothing (2 blocks); query trained under flat095.}\input{tables/levelb_lofo_label_smoothing_flat095}\end{table}
\begin{table}[H]\centering\scriptsize\caption{Level~B sealed RMSE vs.\ budget: leave-one-family-out: long train (2 blocks); query trained under natural.}\input{tables/levelb_lofo_long_train_natural}\end{table}
\begin{table}[H]\centering\scriptsize\caption{Level~B sealed RMSE vs.\ budget: leave-one-family-out: long train (2 blocks); query trained under flat095.}\input{tables/levelb_lofo_long_train_flat095}\end{table}
\begin{table}[H]\centering\scriptsize\caption{Level~B sealed RMSE vs.\ budget: leave-one-family-out: mixup (2 blocks); query trained under natural.}\input{tables/levelb_lofo_mixup_natural}\end{table}
\begin{table}[H]\centering\scriptsize\caption{Level~B sealed RMSE vs.\ budget: leave-one-family-out: mixup (2 blocks); query trained under flat095.}\input{tables/levelb_lofo_mixup_flat095}\end{table}
\begin{table}[H]\centering\scriptsize\caption{Level~B sealed RMSE vs.\ budget: leave-one-family-out: random erasing (2 blocks); query trained under natural.}\input{tables/levelb_lofo_random_erasing_natural}\end{table}
\begin{table}[H]\centering\scriptsize\caption{Level~B sealed RMSE vs.\ budget: leave-one-family-out: random erasing (2 blocks); query trained under flat095.}\input{tables/levelb_lofo_random_erasing_flat095}\end{table}
\begin{table}[H]\centering\scriptsize\caption{Level~B sealed RMSE vs.\ budget: leave-one-family-out: wd strong (2 blocks); query trained under natural.}\input{tables/levelb_lofo_wd_strong_natural}\end{table}
\begin{table}[H]\centering\scriptsize\caption{Level~B sealed RMSE vs.\ budget: leave-one-family-out: wd strong (2 blocks); query trained under flat095.}\input{tables/levelb_lofo_wd_strong_flat095}\end{table}

\section{Post hoc Colab T4 block: cross-device training replication and a 224 px re-run}
\label{sec:colab}
Two job bundles were run on a free Colab Tesla~T4 (PyTorch 2.14, CUDA 13, fp16 autocast) after the sealed unlock; neither touches the frozen predictions or the sealed evaluation, and no Colab run evaluated sealed roots. Both bundles rebuild the Pets cache from the official archive inside Colab; the cache image hashes and the 2950 train / 730 support root IDs are identical to the local ones.

\paragraph{Cross-device replication (job~01).} The 14 Pets/ResNet-18 seed-43 tasks (ERM and six recipes under \emph{natural} and \emph{flat095}) were retrained at $112\times112$ with configurations identical to the local MPS runs. Final-epoch training loss differs by \colabRepLossDiff{} and final training accuracy by \colabRepAccDiff{} on average over the \colabRepTasks{} tasks; the T4 with autocast processes \colabRepThroughput$\times$ the images per second of the fp32 MPS runs. Through an export bug the first version of the notebook shipped only training logs, so the per-image probe responses of this block were not retrieved and no paired-$\Delta$ replication statistic is reported for it (the fixed notebook exports them; \cref{sec:ledger} lists the hours).

\begin{figure}[H]\centering\includegraphics[width=.60\linewidth]{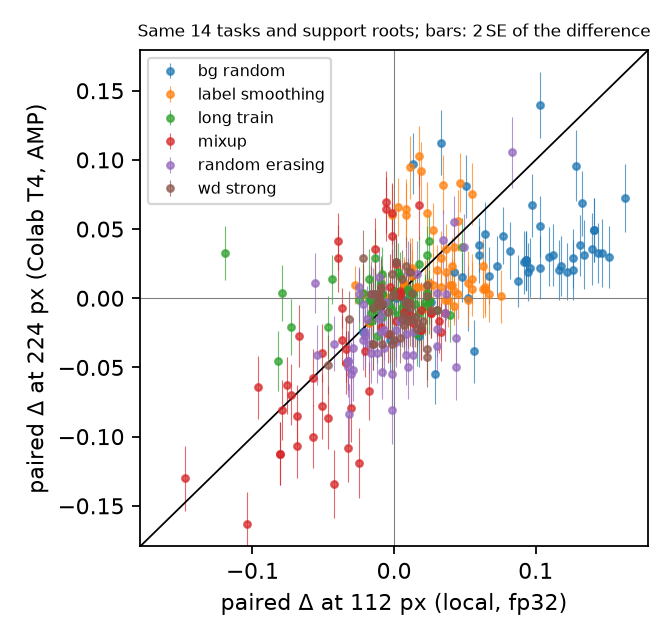}\caption{Paired $\Delta$ at 224\,px vs.\ 112\,px for the 324 cells of \cref{tab:colabres}, coloured by recipe; bars are $2\,$SE of the difference.}\label{fig:colabres}\end{figure}

\paragraph{Resolution sensitivity (job~02).} The 14 seed-29 tasks of the same two training conditions were retrained at $224\times224$ and evaluated on the same 730 support roots under all 16 probes and the 11 target-type interventions (support roots only; the sealed set stays untouched). ERM accuracy on the clean support images rises from \colabResBaseAccLo{} to \colabResBaseAccHi{}. \Cref{tab:colabres} and \cref{fig:colabres} compare the paired effects $\Delta$ (recipe $-$ ERM, same roots) at the two resolutions over \colabResCells{} (task, condition) cells. The correlation is \colabResCorr{}; the RMSE of the difference (\colabResRmseDiff) is as large as the RMS of the $112$\,px effects themselves (\colabResRmsLocal), and \colabResWithin\% of the cells agree within two combined paired standard errors. Of the \colabResDecidable{} cells that are decidable at $112$\,px ($|\Delta|>2\,\mathrm{SE}$), \colabResSignKept\% keep their sign at $224$\,px and \colabResStillDecidable\% remain decidable. The largest shift is the background-randomisation recipe, whose mean paired gain shrinks from \colabResBgLo{} to \colabResBgHi{}; effects of models trained under \emph{flat095} transfer better across resolution (corr.\ \colabResCorrFlat) than those trained under \emph{natural} (\colabResCorrNat). The comparison confounds resolution with device and numeric precision (T4 with fp16 autocast against MPS with fp32), on one seed and on support roots, because the paired responses of the same-resolution replication were not retrieved and no estimate of re-run variation is available. With that caveat, the re-run moves individual paired effects by amounts comparable to the effects themselves while largely preserving which recipes help. The $112$\,px bank should not be read as a forecast for $224$\,px training without a bank at that resolution.
\begin{table}[H]\centering\scriptsize\caption{Paired $\Delta$ on support roots at 224\,px (Colab T4, AMP) vs.\ 112\,px (local, fp32), same 14 tasks and roots. ``Within $2\,$SE'': $|\Delta_{224}-\Delta_{112}|\le 2\sqrt{\mathrm{SE}_{224}^2+\mathrm{SE}_{112}^2}$. ``Sign kept'': share of cells decidable at 112\,px whose sign is unchanged at 224\,px (count in parentheses).}\label{tab:colabres}\adjustbox{max width=\linewidth}{\input{tables/colab_res224}}\end{table}

\section{Resource ledger}
\label{sec:ledger}
All compute for the sealed study ran on one Apple M1 Pro (MPS backend, fp32); \cref{tab:ledger} is generated from \texttt{state/ledger/cost\_ledger.md}, which itself is built from the per-run summaries and the runner and sealed-evaluation logs, including failed and superseded runs. The runner wall time is a memo item (it overlaps training and probe evaluation and adds data loading); the total counts training, probe evaluation, sealed evaluation and throughput tests once each. No paid inference API and no paid cloud GPU was used; the two free Colab T4 jobs of \cref{sec:colab} (\colabTotalHours{} h of runner wall time) are listed separately in the table and are not part of the MPS total.
\begin{table}[H]\centering\small\caption{Resource ledger (hours).}\label{tab:ledger}\adjustbox{max width=\linewidth}{\input{tables/ledger}}\end{table}

\section{Post hoc decomposition of the Level B scores}
\label{sec:levelbdecomp}
This analysis was added after the unlock and changes no forecast. At 800\,s every TVR strategy has retrained all three target conditions on Pets (2.8 on CUB) and revealed all affordable cells, so each sealed target cell has neighbouring cells of the same retrained model pair on support roots. \cref{tab:levelbdecomp} splits the sealed RMSE of natural-trained queries by whether the cell's training condition had been retrained at that budget. The ``copy rule'' forecasts the untouched-image target by the support-root mean of the untouched-image probe at the same condition, the real-background target ($\rho{=}.5$) by the mean of the two real-background probes ($\rho{=}0$ and $1$), and the flat-background target ($\rho{=}.3$) by the mean of the two neighbouring flat-background probes ($\rho{=}.1$ and $.5$); it uses no bank and no model. The expected sampling error is $\sqrt{\mathrm{SE}^2_{\mathrm{support}}+\mathrm{SE}^2_{\mathrm{sealed}}}$ of those cells (for the two-probe copies the support SE is the mean of the two cell SEs). Retrained cells are at or below the expected sampling error for the GP and for the copy rule; the forecasting content of Level~B is in the ``not'' columns. The ``bank mean'' row is over all cells; like-for-like comparisons on the not-retrained cells are in \cref{tab:levelbsame}.
\begin{table}[H]\centering\small\caption{Level~B sealed RMSE on natural-trained queries, split by whether the target cell's training condition was retrained (``retr.'') or not at that budget; ``--'': no such cells. Post hoc; generated from \texttt{results/tables/}\allowbreak\texttt{posthoc\_levelb\_decomposition.csv}.}\label{tab:levelbdecomp}\adjustbox{max width=\linewidth}{\input{tables/levelb_decomp}}\end{table}
\begin{table}[H]\centering\small\caption{Level~B, natural-trained queries, 400\,s: RMSE on the cells whose condition the strategy had \emph{not} retrained, against the bank mean and the same strategy at 60\,s (probes only) on the same cells. Brackets: 90\% bootstrap interval over blocks of the RMSE difference. Post hoc.}\label{tab:levelbsame}\adjustbox{max width=\linewidth}{\input{tables/levelb_same}}\end{table}

\FloatBarrier
\section{Pre-registration ledger}
\label{sec:ledgerprereg}
\paragraph{Fixed in advance.} Fixed in the design document before any sealed outcome was read: the intervention split into probes and targets, the six per-family leave-one-family-out splits and the two held-out splits, the regimes, all predictors and selectors with their hyper-parameter rules, the ablations of paired transport and the baseline contrasts of the primary analysis, the primary contrast, the seed strata, and the scoring metrics. The frozen forecasts are identified by code hashes and by the SHA-256 of every prediction file in the freeze record; the design document itself and the scoring code were not hashed at freeze time, so the chain from design to scores is self-attested; their current hashes can be published as a dated addendum but cannot be back-dated, and we recommend an external timestamp for future studies. A dated addendum (\texttt{research/freeze/}\allowbreak\texttt{FREEZE\_ADDENDUM\_2026-11-09.json}) gives the current SHA-256 of the design document and of the scoring and replay scripts, and a diff of the Level~A scoring script from the scoring run to the released file (\texttt{score\_predictions\_diff\_}\allowbreak\texttt{since\_freeze.patch}; no copy from the freeze itself exists, so the diff cannot show the changes between the freeze and the scoring run, which are the pooled keys and post-unlock contrasts listed below); the released script reproduces \texttt{results/scores.json} byte for byte. The pre-registered rule rejects the hypothesis unless, at $k{=}4$, paired transport reduces RMSE relative to the better of GP + TVR and GP + fixed panel by more than the width of the bootstrap 90\% interval on at least two of the three outer splits, and keeps its advantage when the baseline receives the same covariates. The rule did not specify how the six per-family LOFO splits combine into one outer split; the body uses the pooled view, and paired transport is worse than the better GP strategy on every per-family split (per-family tables in \cref{sec:fulltables}). Its 90\% interval excludes zero on one split (held-out backbone, $-.0033$ against an interval width of .0041), so the rule is met on no split under its literal threshold and on one under a weaker reading; the hypothesis is rejected either way. Three pre-registered quantities are not reported: the cost to reach an RMSE of .02 (no strategy reaches it on the three main splits at any Level~A budget; the lowest RMSE is .021), the rank correlation of targets, and the secondary agreement of mechanism attribution with the design labels (the main paper gives a descriptive mechanism profile instead). The seed strata of the primary contrast are reported in \cref{tab:phrm10} (computed after the unlock). The design allowed every $k$ up to 8; $k{=}5$ and $k{=}7$ were not run.

\paragraph{Added after the unlock.} With the first scoring run: the pooled leave-one-family-out view; the contrasts of GP + TVR against GP + fixed panel, GP + random and bank ridge + TVR; paired transport against the bank mean; the Level~B contrasts of the scoring script; the read-out of the frozen mixture weights; then the Colab block (\cref{sec:colab}). Later, from the same frozen outputs: the Level~B decomposition and like-for-like comparison (\cref{sec:levelbdecomp}); the lookahead-fixed replay; and every other analysis of \cref{sec:posthocreview} (Holm adjustment of the confirmatory and of the exploratory family, clustered intervals, zero-model rules, per-target breakdown, learned probe orders, sibling interpolation, value of a retrain, noise-corrected RMSE, $t_{\mathrm{original}}$ split-out). One memory-bounding change to the paired-transport caches was made between the Level~A replay and the freeze (both code hashes are in the freeze record); re-running one Level~B split reproduced the earlier file byte for byte, and the two held-out Level~B replays were produced with the changed code only.

\section{Post hoc analyses}
\label{sec:posthocreview}
Everything in this section was computed after the sealed unlock from frozen forecasts, sealed scores, support responses and Level~B responses (the released post hoc scripts and their outputs); no forecast changed, nothing here is a pre-registered test unless stated, and none of it is sealed-test confirmatory evidence, because the sealed outcomes were known. Intervals are 90\% percentile bootstrap intervals (1000 resamples); contrasts are means of per-task (Level~B: per-block) RMSE differences unless ``pooled'' is stated. An independent re-computation reproduced all 558 Level~A summary numbers and 324 contrast means used here.

\paragraph{Multiplicity and the ``most robust'' label (\cref{tab:phrm11}).} The confirmatory family is the primary contrast (design document, Sec.~6) and the two comparisons named by the falsification rule (Sec.~7: GP + fixed panel, and the same-covariate aggregate-only ablation) on the three splits; the contrasts are pre-registered with their task-bootstrap intervals from the frozen scoring, while grouping them into one Holm family and the adjusted $p$-values are post hoc. Averaged over the splits, GP + TVR ranks first in 83\% of resamples at $k{=}4$ and in 28\% at $k{=}8$; it has the lowest worst-split RMSE (.0292) and the lowest regret against the per-split best (.0037) at $k{=}4$, and ranks 13th of 27 on adoption error.
\begin{table}[H]\centering\scriptsize\setlength{\tabcolsep}{2pt}\caption{Confirmatory family (pre-registered contrasts at $k{=}4$, R1, with their task-bootstrap intervals from the frozen scoring) with Holm-adjusted $p$ (post hoc), and the bootstrap stability of the lowest-RMSE ranking (post hoc). HB/HD: held-out backbone/dataset.}\label{tab:phrm11}\adjustbox{max width=\linewidth}{\input{tables/ph_rm11_s4p}}\end{table}

\paragraph{Clustered intervals and seed strata (\cref{tab:phrm10}).} Each split has 6 recipe clusters of 8 tasks and 8 shared-ERM-baseline clusters of 6. Three of the four leave-one-family-out contrasts (paired transport over GP, GP over bank ridge, GP + TVR over GP + random) keep their sign and exclude zero under every clustering, while GP + TVR over GP + fixed panel includes zero under every interval; the three held-out-backbone contrasts (paired transport over GP, bank ridge over GP, GP + TVR over GP + fixed panel) include zero under two-way clustering and are undecided at the recipe level.
\begin{table}[H]\centering\scriptsize\caption{Level~A contrasts at $k{=}4$ (R1) with task, ERM-baseline-clustered, recipe-clustered and two-way (recipe $\times$ baseline) bootstrap intervals, and seed strata. Post hoc, except that the seed strata of PT+TVR $-$ GP+TVR are pre-registered (computed after the unlock); the task column is a re-bootstrap; the pre-registered intervals of PT+TVR $-$ GP+TVR are those of \cref{tab:phrm11}.}\label{tab:phrm10}\adjustbox{max width=\linewidth}{\input{tables/ph_rm10}}\end{table}

{\raggedright \paragraph{Zero-model rules (\cref{tab:phrm38}).} The nearest-probe copy forecasts each target by the support-root gain of the available probe nearest in raw $\phi$; exact ties are averaged and \texttt{p\_original} is always available. With all 15 probes the mapping is: \texttt{blur10}$\leftarrow$\texttt{blur06}; \texttt{jpeg15}$\leftarrow$\texttt{jpeg30}; \texttt{occ050}$\leftarrow$\texttt{occ025}; \texttt{flat030}$\leftarrow$mean(\texttt{flat010}, \texttt{flat050}); \texttt{flat070}$\leftarrow$mean(\texttt{flat050}, \texttt{flat090}); \texttt{real050}$\leftarrow$mean(\texttt{real000}, \texttt{real100}); \texttt{real000\_jpeg30}$\leftarrow$\texttt{real000}; \texttt{checker050}$\leftarrow$mean(\texttt{stripes050}, \texttt{noise050}); \texttt{checker010\_blur10} and \texttt{flat010\_down2}$\leftarrow$\texttt{flat010\_blur06}; \texttt{original}$\leftarrow$\texttt{original}. The mappings for the $k{=}4$ subsets follow the same rule and are listed per query in the released post hoc outputs. On leave-one-family-out the all-probe copy's pooled RMSE is lower than the GP's over tasks ($-.0023$ $[-.0043,-.0001]$) but not over recipes ($[-.0051,+.0005]$) or two-way ($[-.0065,+.0017]$), and the mean per-task difference ($-.0013$ $[-.0032,+.0006]$) includes zero (\cref{tab:phs4p}).\par}
\begin{table}[H]\centering\scriptsize\setlength{\tabcolsep}{2pt}\caption{Zero-model Level~A rules (R1): RMSE and adoption error, and pooled differences from GP + TVR (task bootstrap). At $k{=}0$ every copy rule except the full pool reduces to the raw IID rule.}\label{tab:phrm38}\adjustbox{max width=\linewidth}{\input{tables/ph_rm38}}\end{table}

\paragraph{Adoption at $k{=}2$ and the noise floor (\cref{tab:phrm05}).} Adoption errors of the pre-specified strategies with counts, the absolute difference from $\Delta$-on-the-line, and the RMSE corrected for sealed sampling noise, $\sqrt{\mathrm{MSE}-\overline{\mathrm{SE}^2}}$ (noise floor .008, .007, .005). The minimum adoption error over all 27 strategies at $k{=}4$ is .162, .101 and .123 on the three splits.
\begin{table}[H]\centering\scriptsize\setlength{\tabcolsep}{2pt}\caption{Adoption error at $k{=}2$ (R1) and noise-corrected RMSE at $k{=}4$. Bank ridge + TVR at $k{=}2$ cuts the wrong-adoption rate of $\Delta$-on-the-line by 34\% $[15\%,51\%]$ on HB and by 8\% $[-21\%,+29\%]$ on HD.}\label{tab:phrm05}\adjustbox{max width=\linewidth}{\input{tables/ph_rm05}}\end{table}

\paragraph{Per-target errors and target novelty (\cref{tab:phrm23}).} $\|\Delta\phi\|$ is the raw $\phi$ distance to the nearest probe; ``in hull'' means the target's $\phi$ is a convex combination of probe $\phi$s. Errors rise outside the hull and on the new checker family for both GP and bank ridge. Removing the free target \texttt{t\_original} (RMSE .014 for the GP; .016, .016 and .014 for bank ridge) leaves GP + TVR at .030, .028 and .024 and bank ridge + TVR at .039, .024 and .025 on the other ten targets; Table~1 of the main paper gives this RMSE for every row.
\begin{table}[H]\centering\scriptsize\caption{Per-target sealed RMSE at $k{=}4$ for GP + TVR (R1 and R2) and bank ridge + TVR (R1), with novelty class, nearest probe and distance in $\phi$.}\label{tab:phrm23}\adjustbox{max width=\linewidth}{\input{tables/ph_rm23}}\end{table}

\paragraph{Learned probe orders (\cref{tab:phrm27}).} Descriptive extraction from the frozen predictions (no sealed outcome used). GP + TVR and bank ridge + TVR reveal exactly one order per split for every query; paired transport has 2--17 and the hypothesis posterior 8--43 distinct orders at $k{=}8$.
\begin{table}[H]\centering\scriptsize\caption{First four probes revealed by GP + TVR and bank ridge + TVR (one order per split), and the number of distinct $k{=}8$ orders per strategy (PT: paired transport; HP: hypothesis posterior + TVR).}\label{tab:phrm27}\adjustbox{max width=\linewidth}{\input{tables/ph_rm27}}\end{table}

\paragraph{Lookahead-fixed replay (\cref{tab:phrm17}).} The fixed replay changes the revealed sequence for 58\% of LOFO queries at $k{=}4$ and for at most 8\% on the held-out splits (17\% at $k{=}8$). Fixing the defect lowers paired transport's RMSE on LOFO at $k\le4$ by .0009--.0017, leaves it nearly unchanged at $k{=}6$ and raises it by .0008 at $k{=}8$. The defect therefore did not bias the comparison only against the candidate: at $k{=}8$ the fix makes paired transport worse. No conclusion changes.
\begin{table}[H]\centering\scriptsize\setlength{\tabcolsep}{2pt}\caption{Paired transport + TVR with the lookahead defect fixed vs.\ the frozen version (R1), and the fixed version against GP + TVR; last column: share of queries whose revealed sequence is unchanged.}\label{tab:phrm17}\adjustbox{max width=\linewidth}{\input{tables/ph_rm17}}\end{table}

\paragraph{Level~B: sibling interpolation (\cref{tab:phrm31}).} On each strategy's own not-retrained cells (natural-trained queries), the matched probe gains at the available conditions (query condition and retrained siblings; \texttt{t\_real050}$\leftarrow$mean of the two real-background probes, \texttt{t\_flat030}$\leftarrow$mean of \texttt{p\_flat010}, \texttt{p\_flat050}) are copied from the nearest available condition in the order natural $<$ flat050 $<$ flat075 $<$ flat095 (ties broken by $|\Delta\rho_{\mathrm{train}}|$) or interpolated linearly in $\rho_{\mathrm{train}}$ between the nearest conditions below and above. On HD at 200\,s no condition is retrained, so both rules copy the query condition. Results for flat095-trained queries are in the released post hoc outputs.
\begin{table}[H]\centering\scriptsize\setlength{\tabcolsep}{2pt}\caption{Level~B, natural-trained queries: RMSE on the cells whose condition the named strategy did not retrain, for the strategy, the sibling copy and the sibling interpolation; differences with 90\% block-bootstrap intervals.}\label{tab:phrm31}\adjustbox{max width=\linewidth}{\input{tables/ph_rm31}}\end{table}

\paragraph{Level~B: common cells, clustering and the value of a retrain (\cref{tab:phrm16}).} GP + TVR and bank ridge + TVR retrain the same set of conditions in 2 of 12 blocks at 200\,s on the Pets splits (all 12 on CUB, where neither retrains) and in 0 of 12 at 400\,s. On cells that neither retrained, the GP is better than bank ridge at 200\,s on HB ($-.0088$ $[-.0131,-.0043]$, $[-.0127,-.0044]$ over recipes, the two seeds of a recipe resampled together), undecided over blocks on LOFO ($-.0051$ $[-.0231,+.0090]$; $[-.0092,-.0030]$ over recipes) and HD ($+.0264$ $[-.0056,+.0441]$; $[-.0076,+.0459]$); every strategy beats the bank mean on its own not-retrained cells at 400\,s. Recipe clustering widens the Level~B contrasts unevenly: interpolation $-$ bank ridge on LOFO at 400\,s, $[-.0219,-.0057]$ over blocks against $[-.0218,-.0042]$ over recipes; interpolation $-$ GP on LOFO at 200\,s, $[-.0257,-.0042]$ against $[-.0267,+.0022]$; bank ridge after 2 minus 0 retrains, $[-.0343,-.0189]$ against $[-.0370,-.0147]$ on LOFO and $[-.0090,+.0074]$ against $[-.0112,+.0088]$ on HB (\cref{tab:phs4p}; RMSE levels: \eg GP + TVR on LOFO at 400\,s, .030 $[.021,.038]$ over blocks, $[.019,.039]$ over recipes). At 800\,s every decidable cell at a retrained condition is measured (share 1.00, 1.00, .93), so Level~B adoption errors there are measurement. \Cref{tab:phrm16} follows the condition still not retrained after two retrains through 0, 1 and 2 retrained siblings.
\begin{table}[H]\centering\scriptsize\setlength{\tabcolsep}{2pt}\caption{Value of a retrain (natural-trained queries): RMSE on the same not-retrained condition after 0, 1 and 2 retrained sibling conditions, for blocks that pass through all three states; difference with a block-bootstrap interval.}\label{tab:phrm16}\adjustbox{max width=\linewidth}{\input{tables/ph_rm16}}\end{table}

\paragraph{Exploratory contrasts behind the claims (\cref{tab:phs4p}).} The 11 exploratory RMSE contrasts quoted in the abstract, findings or recommendations of the main paper form a second family. \Cref{tab:phs4p} gives each with its task- (Level~B: block-) and recipe-clustered interval and two-sided bootstrap $p$, Holm-adjusted over the 11 under each resampling (Benjamini--Hochberg values are in the released outputs). At the 10\% level three survive Holm under task or block resampling (the all-probe copy trails bank ridge on HB; interpolation beats bank ridge on new families at 400\,s; two sibling retrains lower bank ridge's error on new families) and two of them under recipe resampling: interpolation's lead over bank ridge keeps a recipe-clustered interval that excludes zero, but its recipe-level Holm $p$ is .20. Every other contrast in the table, including the all-probe copy against the GP on new families, is undecided after adjustment.
\begin{table}[H]\centering\scriptsize\caption{Exploratory contrasts quoted in the abstract, findings and recommendations (post hoc family of 11). Level~A: R1, $k{=}4$, pooled RMSE difference except bank ridge $-$ GP (mean per-task difference); Level~B: natural-trained queries, pooled RMSE on not-retrained cells. $p$: two-sided bootstrap ($<$.001 at resolution 1/1000).}\label{tab:phs4p}\adjustbox{max width=\linewidth}{\input{tables/ph_s4p}}\end{table}

\paragraph{Mechanism profile (\cref{tab:mechanism}).} Moved from the body; descriptive, no forecast uses it. The sign of a recipe's decidable sealed gains agrees with that of its IID gain on 95\% of targets for background randomisation and 94\% for label smoothing, but on only 69\% for random erasing and strong weight decay.
\begin{table}[H]\centering\scriptsize
\caption{Mean sealed paired gain $\Delta$ by recipe, training condition and target group (background: real $\rho{=}.5$, flat $\rho{=}.3/.7$, checker; quality: blur $\sigma{=}1.0$, JPEG 15; occlusion: 50\% of the foreground box; joint: two interventions). Descriptive.}
\label{tab:mechanism}
\adjustbox{max width=\linewidth}{\input{tables/mechanism}}
\end{table}

\begin{figure}[H]\centering\includegraphics[width=\textwidth]{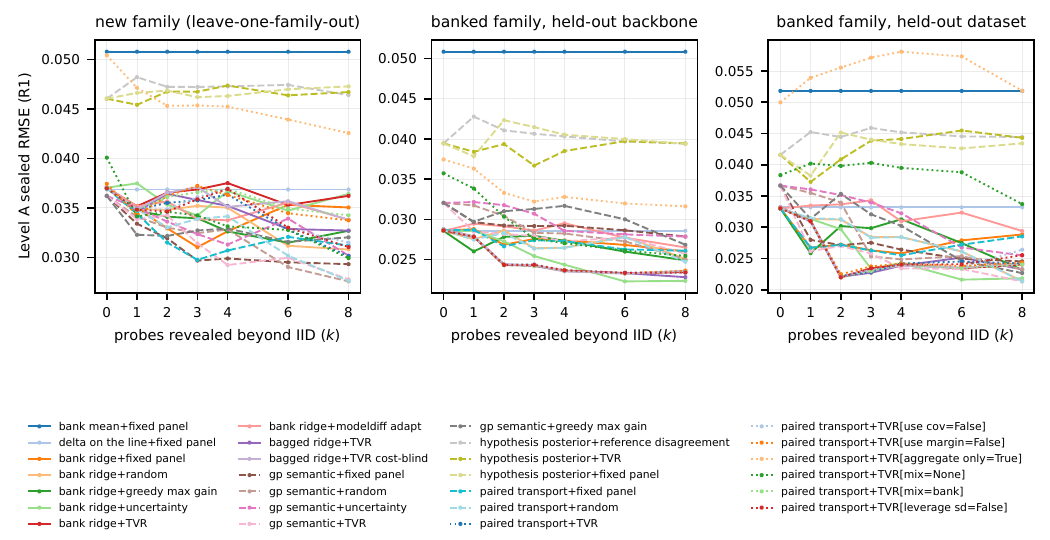}\caption{Level~A sealed RMSE vs.\ probes revealed (R1) for all 27 frozen strategies (identifiers as released; TVR = \texttt{eig\_transductive}).}\label{fig:levelaall}\end{figure}

\paragraph{Full Level~A curves.} \Cref{fig:levelaall} shows every frozen strategy; the body's figure highlights five.

\section{Paired transport: interval and ablations}
\label{sec:ptdetails}
The interval of paired transport comes from leave-one-task-out residuals of the \emph{aggregated} forecast, so that shared roots within a task are respected, scaled by the ridge leverage of the query's mean feature vector among the bank tasks' mean feature vectors, so that a query far from the bank is forecast with less confidence. The mixture weight of each component (image-level transport, aggregate bank ridge on the same probes) is proportional to its held-out predictive likelihood: the product of its leave-one-task-out likelihood on the bank and the likelihood of the query's own revealed probes, each predicted from the other revealed probes under that component; the predictive variance is the mixture variance. Pre-registered ablations drop the mixture (pure transport), the query evidence (bank-only weights), the leverage scaling, the covariates, the margin terms, or the image level altogether (aggregate-only: task-mean features, fixed $\lambda{=}1$, no mixture); the aggregate-only ablation therefore does not isolate the image level. A post hoc read-out of the frozen mixture weights (\texttt{results/tables/posthoc\_mixture\_weights.csv}) gives a median weight below .001 on the image-level component for $k{=}1$--4 on every split (mean .003--.006 on the held-out splits and .10 on LOFO at $k{=}4$, rising to .33 at $k{=}8$ there).

%% file: tables/k4_lofo_pooled_R2.tex
\setlength{\tabcolsep}{3pt}\begin{tabular}{lrrrr}
\toprule
strategy & RMSE & MAE & cov.\ 90\% & adoption err. \\
\midrule
GP semantic + TVR & 0.028 & 0.021 & 0.83 & 0.21 (327) \\
GP semantic + fixed panel & 0.029 & 0.022 & 0.84 & 0.19 (327) \\
GP semantic + random & 0.033 & 0.026 & 0.79 & 0.28 (327) \\
GP semantic + uncertainty & 0.035 & 0.027 & 0.81 & 0.24 (327) \\
\bottomrule
\end{tabular}

%% file: tables/k4_heldout_backbone_R2.tex
\setlength{\tabcolsep}{3pt}\begin{tabular}{lrrrr}
\toprule
strategy & RMSE & MAE & cov.\ 90\% & adoption err. \\
\midrule
GP semantic + TVR & 0.025 & 0.019 & 0.88 & 0.17 (306) \\
GP semantic + fixed panel & 0.028 & 0.021 & 0.87 & 0.20 (306) \\
GP semantic + random & 0.027 & 0.020 & 0.88 & 0.21 (306) \\
GP semantic + uncertainty & 0.028 & 0.022 & 0.94 & 0.21 (306) \\
\bottomrule
\end{tabular}

%% file: tables/k4_heldout_dataset_R2.tex
\setlength{\tabcolsep}{3pt}\begin{tabular}{lrrrr}
\toprule
strategy & RMSE & MAE & cov.\ 90\% & adoption err. \\
\midrule
GP semantic + TVR & 0.024 & 0.016 & 0.92 & 0.14 (316) \\
GP semantic + fixed panel & 0.027 & 0.018 & 0.88 & 0.17 (316) \\
GP semantic + random & 0.026 & 0.018 & 0.90 & 0.16 (316) \\
GP semantic + uncertainty & 0.028 & 0.020 & 0.91 & 0.17 (316) \\
\bottomrule
\end{tabular}